\PassOptionsToPackage{unicode}{hyperref}
\PassOptionsToPackage{hyphens}{url}
\PassOptionsToPackage{dvipsnames,svgnames,x11names}{xcolor}
\documentclass[
  11pt,
]{article}
\usepackage{xcolor}
\usepackage[margin=2.2cm]{geometry}
\usepackage{amsmath,amssymb}
\usepackage{iftex}
\ifPDFTeX
  \usepackage[T1]{fontenc}
  \usepackage[utf8]{inputenc}
  \usepackage{textcomp} 
\else 
  \usepackage{unicode-math} 
  \defaultfontfeatures{Scale=MatchLowercase}
  \defaultfontfeatures[\rmfamily]{Ligatures=TeX,Scale=1}
\fi
\usepackage{lmodern}
\ifPDFTeX\else
\fi
\IfFileExists{upquote.sty}{\usepackage{upquote}}{}
\IfFileExists{microtype.sty}{
  \usepackage[]{microtype}
  \UseMicrotypeSet[protrusion]{basicmath} 
}{}
\makeatletter
\@ifundefined{KOMAClassName}{
  \IfFileExists{parskip.sty}{%
    \usepackage{parskip}
  }{
    \setlength{\parindent}{0pt}
    \setlength{\parskip}{6pt plus 2pt minus 1pt}}
}{
  \KOMAoptions{parskip=half}}
\makeatother
\usepackage{longtable,booktabs,array}
\usepackage{calc} 
\usepackage{etoolbox}
\makeatletter
\patchcmd\longtable{\par}{\if@noskipsec\mbox{}\fi\par}{}{}
\makeatother
\IfFileExists{footnotehyper.sty}{\usepackage{footnotehyper}}{\usepackage{footnote}}
\makesavenoteenv{longtable}
\usepackage{graphicx}
\makeatletter
\newsavebox\pandoc@box
\newcommand*\pandocbounded[1]{
  \sbox\pandoc@box{#1}%
  \Gscale@div\@tempa{\textheight}{\dimexpr\ht\pandoc@box+\dp\pandoc@box\relax}%
  \Gscale@div\@tempb{\linewidth}{\wd\pandoc@box}%
  \ifdim\@tempb\p@<\@tempa\p@\let\@tempa\@tempb\fi
  \ifdim\@tempa\p@<\p@\scalebox{\@tempa}{\usebox\pandoc@box}%
  \else\usebox{\pandoc@box}%
  \fi%
}
\def\fps@figure{htbp}
\makeatother
\NewDocumentCommand\citeproctext{}{}
\NewDocumentCommand\citeproc{mm}{%
  \begingroup\def\citeproctext{#2}\cite{#1}\endgroup}
\makeatletter
 \let\@cite@ofmt\@firstofone
 \def\@biblabel#1{}
 \def\@cite#1#2{{#1\if@tempswa , #2\fi}}
\makeatother
\newlength{\cslhangindent}
\newlength{\csllabelwidth}
\newenvironment{CSLReferences}[2] 
 {\begin{list}{}{%
  \setlength{\itemindent}{0pt}
  \setlength{\leftmargin}{0pt}
  \setlength{\parsep}{0pt}
  \ifodd #1
   \setlength{\leftmargin}{\cslhangindent}
   \setlength{\itemindent}{-1\cslhangindent}
  \fi
  \setlength{\itemsep}{#2\baselineskip}}}
 {\end{list}}
\usepackage{calc}

\newcommand{\CSLLeftMargin}[1]{\parbox[t]{\csllabelwidth}{\strut#1\strut}}
\newcommand{\CSLRightInline}[1]{\parbox[t]{\linewidth - \csllabelwidth}{\strut#1\strut}}

\providecommand{\tightlist}{%
  \setlength{\itemsep}{0pt}\setlength{\parskip}{0pt}}
\usepackage{longtable}\usepackage{booktabs}\usepackage{newunicodechar}\newunicodechar{δ}{\ensuremath{\delta}}\newunicodechar{≥}{\ensuremath{\geq}}\newunicodechar{≤}{\ensuremath{\leq}}\newunicodechar{ρ}{\ensuremath{\rho}}\newunicodechar{×}{\ensuremath{\times}}
\usepackage{bookmark}
\IfFileExists{xurl.sty}{\usepackage{xurl}}{} 
\hypersetup{
  pdftitle={Stage-adaptive versus single-prompt large language model counseling service with the same persona prompt under two conversation models in a public kiosk service},
  pdfauthor={NEXV AI Team1, June Christoph Kang2*},
  colorlinks=true,
  linkcolor={black},
  filecolor={Maroon},
  citecolor={Blue},
  urlcolor={Blue},
  pdfcreator={LaTeX via pandoc}}

\title{Stage-adaptive versus single-prompt large language model
counseling service with the same persona prompt under two conversation
models in a public kiosk service}
\author{NEXV AI Team\textsuperscript{1}, June Christoph
Kang\textsuperscript{2}*}
\date{}

\begin{document}
\maketitle

\textsuperscript{1}NEXV AI Team\footnote{Members of the NEXV AI Team:
  HyunJi Yoon, Hwangoo Song, Se-ill Yun, and Woorim Cho.}, NEXV, Seoul,
Republic of Korea. \textsuperscript{2}Korea University, Seoul, Republic
of Korea. *Corresponding author: cnsla@korea.ac.kr


\section{Abstract}\label{abstract}

\textbf{Background:} Large language model (LLM) counseling services are
usually run with one fixed system prompt and no representation of where
the conversation stands, whereas human counseling is staged. Whether a
server-held stage state fed back to the model is associated with
different conversations, and whether any difference belongs to the
architecture or the model, is not known.

\textbf{Objective:} To compare a single-prompt and a stage-adaptive LLM
counseling service sharing the same 4 persona prompts in one public
kiosk service, and to ask whether differences follow the architecture or
the conversation model.

\textbf{Methods:} We analyzed 8416 free-conversation sessions from
Weromy, an AI counseling kiosk in Korean schools, youth and older-adult
centers, municipal facilities, and exhibitions (January 2025 to
September 2026; GPT-4o arm from November 2026). Three deployments ran
persona prompts with identical text: Orange-public (single prompt,
GPT-4o; 1486 sessions) and two deployments of a stage-adaptive
architecture, Four-Stage Deep Dialogue (FSDD), in which the model
reports a 0-100 counseling-progress score each turn that the server
re-injects into the next prompt, on GPT-4o (FSDD-4o; 63 completed
sessions on these personas) and on GPT-5.1 (FSDD-5.1; 1107 sessions).
Comparing FSDD-4o with Orange-public holds the model constant; comparing
FSDD-4o with FSDD-5.1 holds the architecture constant. We compared
utterance length, lexical valence, classifier-rated affect (primary
outcome: KOTE negative), and AI reply features in sessions with at least
5 user utterances, using Cliff's δ within age strata, and persistence
between the 2 larger arms.

\textbf{Results:} The progress score rose by exactly 10 in 52\% of
turns. Users did not stay longer under FSDD-5.1 than under Orange-public
(δ 0.15, -0.05, and -0.04 by age stratum). With the model held at
GPT-4o, stage-adaptive users wrote longer utterances (architecture
δ=0.45 among adolescents, 0.52 among adults) with higher
classifier-rated negative affect (δ=0.43 and 0.71) and distress (δ=0.36
and 0.59) and lower positive affect (δ=-0.36 and -0.59); with the
architecture held constant, the model contrast was smaller (negative
affect δ=0.25 among adolescents, 95\% CI -0.02 to 0.53; 0.47 among
adults) and exceeded by the architecture contrast among adults
(difference 0.25, bootstrap 95\% CI 0.13-0.38). The affect differences
were attenuated but remained after length adjustment; under GPT-5.1,
adolescents showed the affect difference (δ=0.28) but no length
difference. AI reply length differed mainly by model (median 34, 28, and
47 morphemes under Orange-public, FSDD-4o, and FSDD-5.1; model δ=-1.00,
architecture δ=-0.38).

\textbf{Conclusions:} With the persona held constant, the stage-adaptive
architecture was associated with more negative and more distressed user
utterances under both conversation models, and with longer utterances
under GPT-4o, but not with longer conversations; reply length and
question rate differed mainly by model. The GPT-4o arm is small and
provider-selected, and whether more negative language in an unattended
kiosk is a benefit or a risk cannot be decided from logs.

\section{Introduction}\label{introduction}

People now use conversational agents for everyday mental health support.
In a national survey, US adolescents and young adults who sought mental
health advice from AI chatbots mostly did so without telling
anyone\textsuperscript{\citeproc{ref-mcbain2026chatbot}{1}}; people in
Korea and elsewhere build bespoke support roles for general-purpose
chatbots\textsuperscript{\citeproc{ref-song2025typing}{2},\citeproc{ref-maples2024loneliness}{3}};
and Korean groups have piloted GPT-4-class counseling
chatbots\textsuperscript{\citeproc{ref-kang2025development}{4}} and
installed counseling kiosks in school corridors and municipal lobbies.
The first chatbots with evidence of clinical benefit followed scripted
decision trees\textsuperscript{\citeproc{ref-fitzpatrick2017woebot}{5}}.
Most LLM-based systems are built more simply: one system prompt
describes a persona and response rules, the history is appended, and the
model replies. The design gives the model no explicit representation of
where the conversation stands, the problem that dialogue-state tracking
addresses in task-oriented
systems\textsuperscript{\citeproc{ref-jacqmin2022dst}{6}--\citeproc{ref-yi2025dialoguesurvey}{8}}.
Roadmaps for clinical LLMs call for staged evaluation and inspectable
designs\textsuperscript{\citeproc{ref-stade2024large}{9},\citeproc{ref-lawrence2024opportunities}{10}},
but production evidence on whether an explicit stage state is associated
with different conversations is lacking.

Human counseling proceeds in stages. Helping-skills models describe
movement from exploration through insight to
action\textsuperscript{\citeproc{ref-hill2014helping}{11},\citeproc{ref-egan2014skilled}{12}},
the alliance develops over early
sessions\textsuperscript{\citeproc{ref-bordin1979alliance}{13},\citeproc{ref-horvath1989wai}{14}},
and progress monitoring with feedback improves
outcomes\textsuperscript{\citeproc{ref-lambert2010prevention}{15},\citeproc{ref-lambert2011feedback}{16}}.
In 80,885 crisis-counseling conversations, Althoff et al found ordered
stages and counselors who adapt to the
trajectory\textsuperscript{\citeproc{ref-althoff2016large}{17}}; Zhang
and Danescu-Niculescu-Mizil showed that an axis between advancing and
addressing tracks
progress\textsuperscript{\citeproc{ref-zhang2020balancing}{18}}; and
alignment and sentiment trajectory distinguish high- from low-quality
counseling\textsuperscript{\citeproc{ref-perezrosas2019what}{19}}.
Dialogue-systems research operationalized Hill's stages in the ESConv
corpus\textsuperscript{\citeproc{ref-liu2021esconv}{20}} and built
stage-aware generators that improved offline
metrics\textsuperscript{\citeproc{ref-tu2022misc}{21}--\citeproc{ref-kang2024supporter}{24}}.
Evaluations of LLM counseling services still rely on rated transcripts,
simulated sessions, automatic empathy scoring, lay-rater comparisons, or
a single randomized
trial\textsuperscript{\citeproc{ref-chiu2024computational}{25}--\citeproc{ref-heinz2025therabot}{29}},
and the large observational studies of deployed agents analyze a single
system\textsuperscript{\citeproc{ref-inkster2018wysa}{30}--\citeproc{ref-chin2023potential}{32}}.

No study has compared a stage-free and a stage-aware LLM counseling
service in the same production service with thousands of anonymous
sessions, and in the stage-aware systems that exist the stage cannot be
observed. Real-world use of digital mental health tools is short and
front-loaded\textsuperscript{\citeproc{ref-eysenbach2005law}{33}--\citeproc{ref-baumel2019objective}{35}}.
For a one-off service, what a single kiosk encounter elicits therefore
matters as much as how long it
lasts\textsuperscript{\citeproc{ref-schleider2017ssi}{36}}.

We used a natural comparison created by one vendor's redesign. Weromy, a
Korean AI counseling kiosk, ran a first generation on fixed prompts and
then a second generation, Four-Stage Deep Dialogue, in which the model
emits a 0 to 100 counseling-progress score with every reply, the server
stores it, and the next prompt begins from that state. The score is
logged, so the mechanism can be observed. One first-generation
deployment ran 4 character prompts whose text is identical to 4 of the
second generation's personas, and the vendor later ran the
second-generation architecture on the first generation's conversation
model. The 3 deployments form an incomplete 2 by 2 design, architecture
by model, with the persona held constant: comparing the 2 arms that
share the model holds the model constant, and comparing the 2 arms that
share the architecture holds the architecture constant. We ask whether,
with the persona constant, users persist, disclose, and shift in affect
differently under the stage-adaptive design, and which of those
differences survive a change of model, after first checking that the
stage mechanism behaves as designed. The comparison is observational;
prompt assembly, greeting, speech handling, population, sites, and
period also changed between deployments, so we treat differences as
associations and test how far they survive adjustment.

\section{Methods}\label{methods}

\subsection{Setting and Conditions}\label{setting-and-conditions}

We conducted a retrospective observational analysis of production logs.
Weromy (NEXV, Seoul) is installed in youth centers, schools, municipal
facilities, older-adult welfare centers, universities, and exhibitions
in Korea. A visitor selects an age band and gender, chooses a character
(explicitly in Green and Red; by changing a randomly preselected default
in Orange, FSDD, and Desk), and talks with the AI by voice or keyboard.
Sessions are anonymous except in Desk, where a member identifier links
repeat visits. Logs span January 22, 2025 to September 18, 2026 for the
6 main conditions, with FSDD-4o sessions from November 17, 2026, and
cover only the kiosk free-conversation feature. The input mode of each
utterance (voice or keyboard) is not recorded.

The logs contain 7 deployment conditions (Table 1; Multimedia Appendix
1), 3 of which ran the same 4 persona prompts; they are presented
throughout in the order Orange-public, FSDD-4o, FSDD-5.1.
\emph{Orange-public} is a first-generation single-prompt deployment on
GPT-4o: one fixed character prompt plus user information, a rolling
summary, and the history, with no turn rule and no stage variable. Its 4
characters (designated ages 25-67, instructed to talk together as a
friend rather than advise and to remain non-judgmental) carry persona
text identical to the second generation's set B personas apart from the
character name, a character-count line, and a closing age note (one
differs by a single digit). It was installed at exhibitions, on Seoul's
mobile-welfare buses, in community facilities, and in 5 middle and high
schools. The provider verified prompt identity against the production
database in November 2026; the set B prompts were last edited on May 6,
2026, and the first-generation prompt table has no edit history, so
identity before that date is assumed. Orange has no logged greeting row.

The second generation, \emph{Four-Stage Deep Dialogue (FSDD)}, is
stage-adaptive: each turn the server assembles the system prompt from a
persona, the user profile, a separate response-rule block, a 4-stage
progress rule (introduction 0-20, exploration 21-50, deepening 51-80,
closure 81-100), the previous turn's progress score, summaries, and
recent history, and calls the conversation model; the model reports its
estimate with each reply (+10 as the usual step; +7 to +9 after a short
reply; 15 or more after deep emotion; 85 or more on a closing signal),
and the server stores and re-injects it. At 90 or more the interface
moves to a results screen, and from March 4, 2026, an ``immediate
confirm'' button that appears after 3 user utterances also ends the
dialogue (54 earlier sessions had no button). FSDD ran 8 personas; 4 of
them (set B) account for 63.5\% of sessions, and only set B sessions
enter the persona-fixed comparison. FSDD ran on two conversation models.
\emph{FSDD-4o} is the architecture on GPT-4o, from November 17, 2026,
with the progress loop, persona prompts, and response-rule block
unchanged; it shares its model with Orange-public and its architecture
with FSDD-5.1, and the provider delivered its completed sessions with at
least 5 user utterances as transcripts with persona, age band, and
progress metadata and no gender. \emph{FSDD-5.1} is the same
architecture on GPT-5.1 during the main period. Speech input differed
between generations: Orange replaced the transcript with each finalized
speech segment, whereas the FSDD arms concatenated segments. The
provider's documentation and logs name the conversation models (GPT-4o,
GPT-5.1) and record token counts for FSDD, but no model snapshot
identifier, so the GPT-4o used by Orange-public in 2025 and by FSDD-4o
in November 2026 may differ.

Four further conditions are supporting contrasts and are described in
Multimedia Appendix 1: \emph{Green} (single prompt, 4 informal
10-year-old-friend characters, students) and \emph{Orange-school}
(single prompt, 5 solution-giving school characters) share
Orange-public's architecture and model but not its persona text;
\emph{Red} is turn-scripted (4 Korean characters, with 7 English
characters reachable through a language toggle; the message list is
replaced without the persona at the 4th and 7th AI responses, after
which the input normally closes) and is kept outside the single-prompt
versus stage-adaptive comparison; \emph{Desk} is a fork of FSDD for
older-adult centers that kept the assembly and GPT-5.1 but removed the
progress loop and embedded the conversation in a course (physiological
measurement, survey, conversation, meditation). No condition other than
FSDD changed its conversation model during the period.

\subsection{Data}\label{data}

Every analysis used rows marked as actual dialogue turns from
non-internal devices, as required by the provider; closing-result rows,
system messages, and demonstration devices were excluded. On the
provider's session lists of November 2026 we further excluded 6 Red
sessions from a demonstration device, 164 Red sessions held with
English-language characters, and 63 test sessions created at
installation or rehearsal and later deleted from the production database
(FSDD 33, of which 25 in set B; Desk 30). Orange sessions were assigned
to Orange-school or Orange-public, and FSDD sessions to set B or other
personas, from session-level mapping files supplied by the provider (no
personal data); a site-based rule would have misassigned 184 Orange
sessions. A user utterance is a non-empty user input; the AI greeting is
excluded from counts. Orange logs no greeting row, so a visitor who
leaves after entering a profile appears only as a profile record (about
4\% of Orange starters), whereas such visits appear as greeting-only
sessions in the other conditions. Age groups came from the self-selected
band, and the bands differ between generations: Orange-public offers 19
and under, 20-39, 40-64, and 65 and over, whereas FSDD offers 10-16,
17-19, each decade from the 20s to the 50s, and 60 and over. Adolescents
are therefore the bands up to age 19 in both (including children at
school sites), adults are 20-64 in Orange-public and 20-59 in FSDD, and
older adults are 65 and over in Orange-public and 60 and over in FSDD;
users aged 60-64 fall in the adult stratum under Orange-public and in
the older-adult stratum under FSDD and cannot be separated. The
provider's correction that recoded the band ``19 and under'' (297
Orange-public sessions) from adult to adolescent was applied. Completion
flags were not compared across conditions; FSDD sessions were labeled by
exit path (closure threshold, confirm button, or dropout).

\subsection{Measures}\label{measures}

User outcomes were restricted to published instruments. Utterances were
segmented with the Kiwi morphological
analyzer\textsuperscript{\citeproc{ref-lee2024kiwi}{37}}, and utterance
length was the number of morphemes. Lexical valence was the mean
polarity (-2 to +2) of the morphemes matched in the KNU sentiment
lexicon\textsuperscript{\citeproc{ref-park2018knu}{38}}, defined for
sessions with at least 1 match. Contextual emotion was scored with KOTE,
a 44-label Korean emotion classifier trained on online
comments\textsuperscript{\citeproc{ref-jeon2024kote}{39}}, summarized as
the mean probability over 21 negative labels (KOTE negative), over 15
positive labels (KOTE positive), and an analyst-defined distress index
(maximum over exhaustion, anxiety, sadness, despair). Persistence was
the number of user utterances per session and, in person-period form,
whether the session ended after each utterance. Three surface markers of
AI replies served as checks of the mechanism and the prompt rules: a
question mark, the share of sentence-final endings in the polite
register (from Kiwi's ending tags), and a closing-language pattern (a
regular expression given in Multimedia Appendix 1 that was not validated
by hand coding); Red's 4th and 7th responses were excluded from them. An
earlier version of the analysis also used word-category rates from a
study-specific dictionary, with language style matching and AI advice
markers derived from it; these were removed because the dictionary had
not been validated, and KOTE positive was added to the utterance
features in their place.

\subsection{Statistical Analysis}\label{statistical-analysis}

Distributions were right-skewed, so we report medians with interquartile
ranges (IQRs) and Cliff's
δ\textsuperscript{\citeproc{ref-cliff1993dominance}{40}} with bootstrap
95\% CIs; \textbar δ\textbar{} of 0.11, 0.28, and 0.43 are small,
medium, and
large\textsuperscript{\citeproc{ref-vargha2000critique}{41}}. The
persona-fixed comparison has 3 arms and 2 factor contrasts: FSDD-4o
minus Orange-public (architecture contrast, model held at GPT-4o) and
FSDD-4o minus FSDD-5.1 (model contrast, architecture held constant),
with FSDD-5.1 minus Orange-public as the combined contrast. The primary
outcome is the session mean KOTE negative probability; the other
features are secondary. Because FSDD-4o contains only completed sessions
with at least 5 user utterances, the 3 arms were compared on a common
selection, sessions with at least 5 user utterances and, for the FSDD
arms, an exit through the closure threshold or the confirm button,
within age strata, on the 6 utterance features (utterance length,
first-utterance length, lexical valence, and KOTE negative, positive,
and distress;
Holm-adjusted\textsuperscript{\citeproc{ref-holm1979sequential}{42}}
within each age stratum and contrast), on AI reply length, question
share, and polite endings with the greeting excluded, and on
within-session affect change (second-half minus first-half mean of each
KOTE index after removing the final utterance, a farewell check).
Because the classifier scores depend on utterance length, the affect
contrasts were repeated on utterance-level residuals from a regression
of each index on log morphemes, and in session-level linear models
adjusting for age, utterance count, and median length with
site-clustered standard errors. Because one arm enters both factor
contrasts, the difference between the architecture and model contrasts
was estimated with a joint bootstrap that resamples sessions within each
arm (2000 draws); a bootstrap that resamples sites (1000 draws) gives
site-clustered CIs for each contrast where the arms span enough sites.
The 3-arm contrasts were repeated with the first user utterance removed,
and the combined contrast with FSDD-5.1 dropouts of at least 5
utterances included (Table A10). Persistence and exit paths cannot be
compared for a selected arm, so they were compared between Orange-public
and FSDD-5.1 in all sessions with at least 1 user utterance: utterance
counts with negative binomial
regression\textsuperscript{\citeproc{ref-gardner1995counts}{43}}
adjusted for gender and site type (HC0 and site-clustered standard
errors), the per-utterance probability of ending with complementary
log-log discrete-time
models\textsuperscript{\citeproc{ref-singer1993time}{44},\citeproc{ref-allison1982discrete}{45}}
on utterances 1 to 5, and the within-session change with an
utterance-level linear mixed model with an arm by half interaction. The
utterance features were also compared between these 2 arms in all
sessions with at least 1 user utterance, in sessions with at least 2,
with FSDD-5.1 restricted to sessions from May 7, 2026, with the first
utterance removed, within utterances 2 to 5, at each utterance index,
and label by label (Tables A5 and A8). Within FSDD-5.1, mixed models
with a session random
intercept\textsuperscript{\citeproc{ref-bates2015lme4}{46}} tested
whether the injected band predicted AI behavior beyond turn number.
Supporting contrasts, specified in the same way, compare FSDD set B with
FSDD's other personas (same architecture and model), FSDD with Green and
Orange-school among adolescents, and FSDD with Red and with Desk among
adults and older adults (Multimedia Appendix 2). The families were
re-specified after the provider's November 2026 verification reversed
which deployment shares FSDD's persona text, and word-category measures
from an unvalidated dictionary were dropped at the same time; the
earlier specification and its results are archived with the code.
Analyses used R 4.4.2\textsuperscript{\citeproc{ref-rcoreteam2025}{47}}
and Python 3.11; the code is available from the corresponding author.

\section{Results}\label{results}

\subsection{Sample}\label{sample}

The analysis set comprised 8416 sessions: 8314 sessions with 38,478
turns and 32,407 user utterances across the 6 conditions of the main
period (Table 1; flow in Table A1b) and 102 FSDD-4o sessions (45
adolescents, 50 adults, 7 older adults; 63 on set B personas). The
persona-fixed arms comprised 1486 Orange-public sessions (20\%
adolescent, 61\% adult, 19\% older adult), 63 FSDD-4o set B sessions (29
adolescents, 29 adults, 5 older adults), and 1107 FSDD-5.1 set B
sessions (30\% adolescent, 63\% adult, 7\% older adult among those who
spoke). On the common selection the 3 arms had 475, 63, and 250
sessions. Median user utterances were 3 in Orange-public and FSDD-5.1;
32\% and 25\% of their sessions reached 5. FSDD set B and FSDD's other
personas did not differ in persistence (Table A4d).

\textbf{Table 1. The 7 deployment conditions and their role in the
analysis (kiosk free-conversation sessions, standard filter).} SP =
single prompt; SA = stage-adaptive prompt orchestration (model-reported
0-100 progress score re-injected each turn); AP = assembled prompt
without a stage variable. Orange-public's four characters and FSDD's
four set B personas carry identical persona text (name, character-count
line and age note aside), so that pair holds the persona constant while
architecture, model (GPT-4o vs GPT-5.1), response-rule block and sites
differ. User utterances exclude the AI greeting.

{\def\LTcaptype{none} 
\begin{longtable}[]{@{}
  >{\raggedright\arraybackslash}p{(\linewidth - 14\tabcolsep) * \real{0.1574}}
  >{\raggedright\arraybackslash}p{(\linewidth - 14\tabcolsep) * \real{0.1667}}
  >{\raggedright\arraybackslash}p{(\linewidth - 14\tabcolsep) * \real{0.0370}}
  >{\raggedright\arraybackslash}p{(\linewidth - 14\tabcolsep) * \real{0.2500}}
  >{\raggedleft\arraybackslash}p{(\linewidth - 14\tabcolsep) * \real{0.0417}}
  >{\raggedright\arraybackslash}p{(\linewidth - 14\tabcolsep) * \real{0.1343}}
  >{\raggedright\arraybackslash}p{(\linewidth - 14\tabcolsep) * \real{0.1389}}
  >{\raggedleft\arraybackslash}p{(\linewidth - 14\tabcolsep) * \real{0.0741}}@{}}
\toprule\noalign{}
\begin{minipage}[b]{\linewidth}\raggedright
Condition
\end{minipage} & \begin{minipage}[b]{\linewidth}\raggedright
Architecture
\end{minipage} & \begin{minipage}[b]{\linewidth}\raggedright
Model
\end{minipage} & \begin{minipage}[b]{\linewidth}\raggedright
Role in this paper
\end{minipage} & \begin{minipage}[b]{\linewidth}\raggedleft
Sessions
\end{minipage} & \begin{minipage}[b]{\linewidth}\raggedright
Adolescent / adult / older \%
\end{minipage} & \begin{minipage}[b]{\linewidth}\raggedright
User utterances, median (IQR)
\end{minipage} & \begin{minipage}[b]{\linewidth}\raggedleft
≥5 utterances \%
\end{minipage} \\
\midrule\noalign{}
\endhead
\bottomrule\noalign{}
\endlastfoot
Green (SP, student) & single-prompt & gpt-4o & Secondary comparator
(different prompt text) & 1764 & 95 / 5 / 0 & 3 (1-6) & 32.7 \\
Red (turn-scripted, 7-turn cap) & turn-scripted & gpt-4o & Auxiliary:
switches prompt by turn count & 1334 & 13 / 74 / 13 & 1 (1-4) & 21.1 \\
Orange-school (SP, persona set A) & single-prompt & gpt-4o & Secondary
comparator (different prompt text) & 813 & 89 / 0 / 0 (11 unknown) & 2
(1-4) & 19.3 \\
Orange-public (SP, persona set B) & single-prompt & gpt-4o &
Persona-fixed arm: single prompt, GPT-4o (same persona text as FSDD set
B) & 1486 & 20 / 61 / 19 & 3 (2-5) & 32.0 \\
FSDD-4o (SA, GPT-4o) & stage-adaptive & gpt-4o & Persona-fixed arm: same
architecture as FSDD, model GPT-4o (completed sessions, \textgreater=5
utterances only) & 102 & 44 / 49 / 7 & 8 (6-9) & 100.0 \\
FSDD-5.1 (SA, progress loop) & stage-adaptive & gpt-5.1 & Persona-fixed
arm: stage-adaptive, GPT-5.1 (set B personas = 1107 sessions) & 1743 &
30 / 64 / 6 & 3 (1-5) & 25.5 \\
Desk (AP, no progress) & assembled prompt, no stage variable & gpt-5.1 &
Auxiliary: same model, no progress loop & 1174 & 6 / 38 / 56 & 3 (1-8) &
41.3 \\
\end{longtable}
}

\subsection{Manipulation Check: Progress Score and Session
Endings}\label{manipulation-check-progress-score-and-session-endings}

In FSDD-5.1 the progress score rose almost linearly (medians 10, 20, 32,
42, 53, 66, 78, 88, and 94 at turns 2-10; median slope 10.6 per turn,
IQR 10.0-11.7). Of 5557 increments, 52.4\% were exactly +10, 7.3\% were
+7 to +9, and 11.5\% were 15 or more; after a user utterance of fewer
than 10 characters the prescribed +7 to +9 step occurred in 11.1\% of
cases. The score therefore behaves like an instructed counter, and we
treat it as a manipulation check (Table A2). At fixed turn number the
injected band predicted whether the AI asked a question
(likelihood-ratio \emph{P}\textless.001), reply length (\emph{P}=.002),
and closing language (\emph{P}=.005), but closing language rose only
from 3\% to 7\% of replies and questions remained in 73\% of
closure-band replies. Because the score rises almost deterministically
with turn, this is necessary but not sufficient evidence that the model
acts on the state. In FSDD-5.1, 17.7\% of sessions reached the closure
threshold (the median trajectory crosses 90 at the tenth turn), 26.3\%
ended through the confirm button (53\% of them at the first utterance at
which it appears), and 56.0\% dropped out (of all 1743 sessions,
including 309 with no user utterance; among the 1434 that spoke, 21.5\%,
31.9\%, and 46.5\%). The probability of ending through the button peaked
at 0.28 at the third utterance and through the threshold at 0.37 and
0.83 at the eighth and ninth, while dropout fell to 0.05 or below from
the fourth utterance on (Figure 1). Under Orange-public the
per-utterance probability of ending was 0.19 to 0.30 at every index from
1 to 8 (Table A4b). In FSDD-4o, 54 of the 102 delivered sessions had
reached a progress score of 90 or more; per-turn scores were not
delivered.

\begin{figure}
\centering
\pandocbounded{\includegraphics[keepaspectratio,alt={FSDD-5.1 sessions: probability of ending by each exit path after user utterance t, given that it reached t. Conversations end through the interface (confirm button, closure threshold) or by dropout.}]{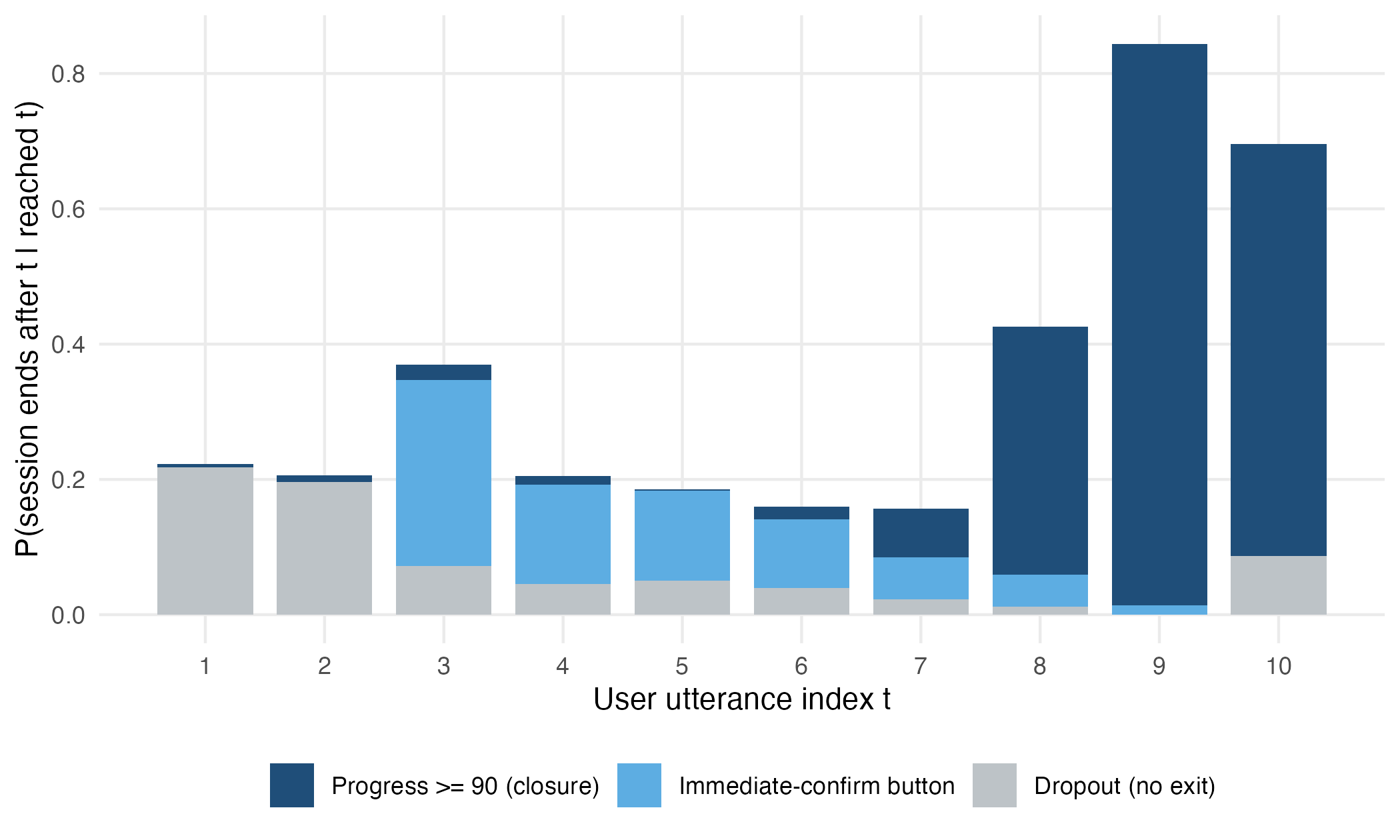}}
\caption{FSDD-5.1 sessions: probability of ending by each exit path
after user utterance t, given that it reached t. Conversations end
through the interface (confirm button, closure threshold) or by
dropout.}
\end{figure}

The register check confirmed that the shared persona text was in force:
excluding the scripted opening greeting, on the common selection the
median session share of polite sentence endings was 93\% under
Orange-public, 94\% under FSDD-4o set B, and 92\% under FSDD-5.1 set B
(Table 3), whereas FSDD's other personas, which are informal characters,
used them in 22\% of replies (Table A3).

\subsection{Persistence}\label{persistence}

Persistence could be compared only between the 2 unselected arms, and
under FSDD it is capped by design: the confirm button appears after 3
utterances and the closure threshold ends most sessions by the ninth.
Users did not stay longer under FSDD-5.1 than under Orange-public. Among
adolescents FSDD-5.1 set B users wrote more utterances (δ=0.15, 95\% CI
0.05-0.24), but the adjusted count ratio (IRR 1.11, 95\% CI 0.86-1.42)
and the hazard ratio of ending over utterances 1 to 5 (HR 0.74, 95\% CI
0.53-1.03) included 1, and the difference shrank to δ=0.06 when FSDD-5.1
was restricted to sessions from May 7, 2026, after which its prompts
were not edited. Among adults the difference was small and in the other
direction (δ=-0.05, 95\% CI -0.11 to 0.01; 0.02 in sessions with at
least 2 utterances; HR 0.91, 95\% CI 0.80-1.04), and among older adults
there was none (δ=-0.04; Table A4a). The shape of ending differed
because FSDD's exits are designed (interaction \emph{P}\textless.001),
but within FSDD the persona set did not change the shape (\emph{P}=.70
and .67; Table A4c).

\subsection{Utterance Length and Affect Under the 3
Deployments}\label{utterance-length-and-affect-under-the-3-deployments}

Table 2 and Figure 2 give the persona-fixed comparison on the common
selection. With the model held at GPT-4o, users of the stage-adaptive
architecture wrote longer and more negative utterances than users of the
single prompt. Among adolescents (29 vs 84 sessions), utterance length
δ=0.45 (95\% CI 0.19-0.67), first-utterance length δ=0.42, KOTE negative
δ=0.43 (0.20-0.66), KOTE positive δ=-0.36, and distress δ=0.36 (Holm
\emph{P}≤.011), with lexical valence δ=-0.14 (Holm \emph{P}=.26). Among
adults (29 vs 267 sessions), length δ=0.52, first-utterance length
δ=0.67, valence δ=-0.33, KOTE negative δ=0.71 (0.59-0.82), KOTE positive
δ=-0.59, and distress δ=0.59 (all Holm \emph{P}≤.003). The older-adult
stratum of FSDD-4o had 5 sessions and is shown in Table A9 only.

With the architecture held constant, the model contrast was smaller.
Against FSDD-5.1, FSDD-4o adolescents wrote longer utterances (δ=0.36,
95\% CI 0.14-0.57) and were not clearly more negative (KOTE negative
δ=0.25, -0.02 to 0.53; distress δ=0.22, -0.01 to 0.48), and FSDD-4o
adults wrote utterances of similar length (δ=-0.13) with higher KOTE
negative (δ=0.47, 0.25-0.64) and lower positive (δ=-0.37). The combined
contrast, FSDD-5.1 minus Orange-public on the same selection, was
smaller than the architecture contrast for adolescents (length δ=0.04;
KOTE negative δ=0.28, 0.10-0.44) and, for adults, close to it in length
(δ=0.50) and smaller in negative affect (KOTE negative δ=0.36,
0.25-0.46). The user-side differences from the single prompt were
therefore present under both models in affect, and in length under
GPT-4o only among adolescents.

The combined contrast in the full sample (all sessions with at least 1
user utterance; 902 vs 1486) gave the same picture with narrower
intervals: adults δ=0.26 for length, -0.18 for valence, 0.35 for KOTE
negative, -0.31 for KOTE positive, and 0.33 for distress; older adults
0.23, -0.42, 0.43, -0.46, and 0.37; adolescents 0.09, -0.16, 0.28,
-0.18, and 0.10 (Table A5). These differences held in sessions with at
least 2 utterances, in FSDD-5.1 sessions from May 7, 2026, in models
adjusting for age, gender, site type, and the number of utterances
(Table A5), and with the first user utterance removed (adults: length
δ=0.27, KOTE negative δ=0.28; Table A8). Within FSDD-5.1, persona set
made no difference to any utterance feature (\textbar δ\textbar≤0.06,
all Holm \emph{P}≥.96; Table A5). The higher negative affect was spread
across KOTE's 21 negative labels; among adults the largest differences
were for burden, disappointment, self-defeat, despair, guilt, and
exhaustion (δ=0.34-0.37), the smallest for absurdity, anger, disgust,
embarrassment, and irritation (δ=0.16-0.20), and the no-emotion label
did not differ (δ=-0.04; Table A8).

Adjustment for utterance length attenuated the affect contrasts without
removing them for KOTE negative. On utterance-level residuals from a
regression of each KOTE index on log morphemes (Table A10a), the
architecture contrast was δ=0.64 (95\% CI 0.49-0.77) for KOTE negative
and 0.45 (0.27-0.59) for distress among adults (raw 0.71 and 0.59) and
0.35 (0.13-0.60) and 0.24 (-0.01 to 0.50) among adolescents (raw 0.43
and 0.36); the model contrast was 0.50 and 0.33 among adults and 0.15
and 0.13 among adolescents; the combined contrast fell from 0.36 to 0.22
and from 0.38 to 0.18 among adults and was 0.26 and 0.12 among
adolescents. In session-level models adjusting for age, utterance count,
and median length with site-clustered standard errors, KOTE negative was
higher than under Orange-public by 0.069 (SE 0.011) under FSDD-4o and by
0.033 (SE 0.006) under FSDD-5.1 on the 0-1 scale (Table A10b). The
architecture contrast exceeded the model contrast for KOTE negative by
0.25 among adults (session-bootstrap 95\% CI 0.13-0.38) and by 0.18
among adolescents (0.03-0.34), and for distress by 0.36 (0.23-0.50) and
0.14 (-0.02 to 0.30; Table A10d). Resampling sites instead of sessions
(Table A10c) widened the adolescent intervals, in which the architecture
contrast was 0.43 (0.02-0.63) for KOTE negative and 0.45 (-0.14 to 0.75)
for length; for adults the FSDD-4o sessions come from 2 sites, so site
resampling is uninformative there. With the first user utterance removed
from all 3 arms, the architecture contrast was 0.64 for KOTE negative
among adults and 0.39 among adolescents, and the model contrast 0.43 and
0.24. Including FSDD-5.1 sessions that dropped out after at least 5
utterances changed the combined contrast by at most 0.05.

\textbf{Table 2. Three deployments of the same 4 personas: Orange-public
(single prompt, GPT-4o), FSDD-4o (stage-adaptive, GPT-4o) and FSDD-5.1
(stage-adaptive, GPT-5.1), within age strata, on the common selection
(sessions with at least 5 user utterances; completed sessions for the
FSDD arms).} Cliff's δ with 95\% bootstrap CI. Architecture = FSDD-4o
minus Orange-public (model held at GPT-4o); model = FSDD-4o minus
FSDD-5.1 (architecture held constant); both = FSDD-5.1 minus
Orange-public. Positive δ indicates higher values under the first-named
arm. Older adults (5 FSDD-4o sessions) are in Table A17. Holm over the 6
features within age stratum for the architecture and model contrasts.

{\def\LTcaptype{none} 
\begin{longtable}[]{@{}
  >{\raggedright\arraybackslash}p{(\linewidth - 16\tabcolsep) * \real{0.1111}}
  >{\raggedright\arraybackslash}p{(\linewidth - 16\tabcolsep) * \real{0.1111}}
  >{\raggedright\arraybackslash}p{(\linewidth - 16\tabcolsep) * \real{0.1111}}
  >{\raggedright\arraybackslash}p{(\linewidth - 16\tabcolsep) * \real{0.1111}}
  >{\raggedright\arraybackslash}p{(\linewidth - 16\tabcolsep) * \real{0.1111}}
  >{\raggedright\arraybackslash}p{(\linewidth - 16\tabcolsep) * \real{0.1111}}
  >{\raggedright\arraybackslash}p{(\linewidth - 16\tabcolsep) * \real{0.1111}}
  >{\raggedright\arraybackslash}p{(\linewidth - 16\tabcolsep) * \real{0.1111}}
  >{\raggedright\arraybackslash}p{(\linewidth - 16\tabcolsep) * \real{0.1111}}@{}}
\toprule\noalign{}
\begin{minipage}[b]{\linewidth}\raggedright
Outcome
\end{minipage} & \begin{minipage}[b]{\linewidth}\raggedright
Age
\end{minipage} & \begin{minipage}[b]{\linewidth}\raggedright
n Orange-public / FSDD-4o / FSDD-5.1
\end{minipage} & \begin{minipage}[b]{\linewidth}\raggedright
Median Orange-public / FSDD-4o / FSDD-5.1
\end{minipage} & \begin{minipage}[b]{\linewidth}\raggedright
δ architecture (95\% CI)
\end{minipage} & \begin{minipage}[b]{\linewidth}\raggedright
P (Holm)
\end{minipage} & \begin{minipage}[b]{\linewidth}\raggedright
δ model (95\% CI)
\end{minipage} & \begin{minipage}[b]{\linewidth}\raggedright
P (Holm)
\end{minipage} & \begin{minipage}[b]{\linewidth}\raggedright
δ both (95\% CI)
\end{minipage} \\
\midrule\noalign{}
\endhead
\bottomrule\noalign{}
\endlastfoot
Utterance length (morphemes) & Adolescent (≤19) & 84 / 29 / 82 & 6 / 10
/ 6 & 0.448 (0.185, 0.672) & 0.002 & 0.362 (0.143, 0.566) & 0.023 &
0.041 (-0.151, 0.211) \\
Utterance length (morphemes) & Adult (20-59; Orange-public 20-64) & 267
/ 29 / 145 & 7 / 12 / 13 & 0.522 (0.333, 0.695) & \textless.001 & -0.134
(-0.341, 0.038) & 0.509 & 0.499 (0.4, 0.598) \\
First-utterance length (morphemes) & Adolescent (≤19) & 84 / 29 / 82 &
3.5 / 7 / 5 & 0.422 (0.168, 0.639) & 0.003 & 0.278 (0.045, 0.495) &
0.130 & 0.167 (-0.016, 0.339) \\
First-utterance length (morphemes) & Adult (20-59; Orange-public 20-64)
& 267 / 29 / 145 & 5 / 17 / 8 & 0.668 (0.474, 0.824) & \textless.001 &
0.343 (0.15, 0.524) & 0.014 & 0.307 (0.201, 0.411) \\
Lexical valence (KNU; higher = more positive) & Adolescent (≤19) & 82 /
29 / 81 & 0 / -0.3 / -0.6 & -0.141 (-0.344, 0.053) & 0.260 & 0.233
(0.011, 0.424) & 0.190 & -0.313 (-0.481, -0.147) \\
Lexical valence (KNU; higher = more positive) & Adult (20-59;
Orange-public 20-64) & 259 / 29 / 145 & 0 / -0.5 / -0.286 & -0.332
(-0.516, -0.148) & 0.003 & -0.086 (-0.301, 0.172) & 0.509 & -0.274
(-0.376, -0.18) \\
KOTE negative (0-1) & Adolescent (≤19) & 84 / 29 / 82 & 0.14 / 0.2 /
0.17 & 0.429 (0.204, 0.658) & 0.003 & 0.249 (-0.017, 0.53) & 0.189 &
0.277 (0.098, 0.441) \\
KOTE negative (0-1) & Adult (20-59; Orange-public 20-64) & 267 / 29 /
145 & 0.127 / 0.222 / 0.175 & 0.712 (0.589, 0.815) & \textless.001 &
0.465 (0.25, 0.643) & \textless.001 & 0.36 (0.252, 0.457) \\
KOTE positive (0-1) & Adolescent (≤19) & 84 / 29 / 82 & 0.193 / 0.137 /
0.149 & -0.355 (-0.567, -0.127) & 0.011 & -0.145 (-0.4, 0.118) & 0.250 &
-0.276 (-0.46, -0.09) \\
KOTE positive (0-1) & Adult (20-59; Orange-public 20-64) & 267 / 29 /
145 & 0.201 / 0.116 / 0.156 & -0.587 (-0.737, -0.401) & \textless.001 &
-0.373 (-0.581, -0.121) & 0.008 & -0.322 (-0.428, -0.217) \\
KOTE distress (0-1) & Adolescent (≤19) & 84 / 29 / 82 & 0.324 / 0.419 /
0.338 & 0.362 (0.124, 0.602) & 0.011 & 0.222 (-0.012, 0.478) & 0.190 &
0.133 (-0.044, 0.306) \\
KOTE distress (0-1) & Adult (20-59; Orange-public 20-64) & 267 / 29 /
145 & 0.348 / 0.527 / 0.461 & 0.592 (0.461, 0.709) & \textless.001 &
0.229 (0.037, 0.439) & 0.155 & 0.383 (0.293, 0.48) \\
\end{longtable}
}

\begin{figure}
\centering
\pandocbounded{\includegraphics[keepaspectratio,alt={Cliff's δ with 95\% bootstrap CIs for the 3 persona-fixed contrasts on the common selection, by age stratum. Architecture: FSDD-4o minus Orange-public (GPT-4o in both); model: FSDD-4o minus FSDD-5.1 (same architecture); both: FSDD-5.1 minus Orange-public. Dotted lines mark \textbar δ\textbar=0.28 (medium).}]{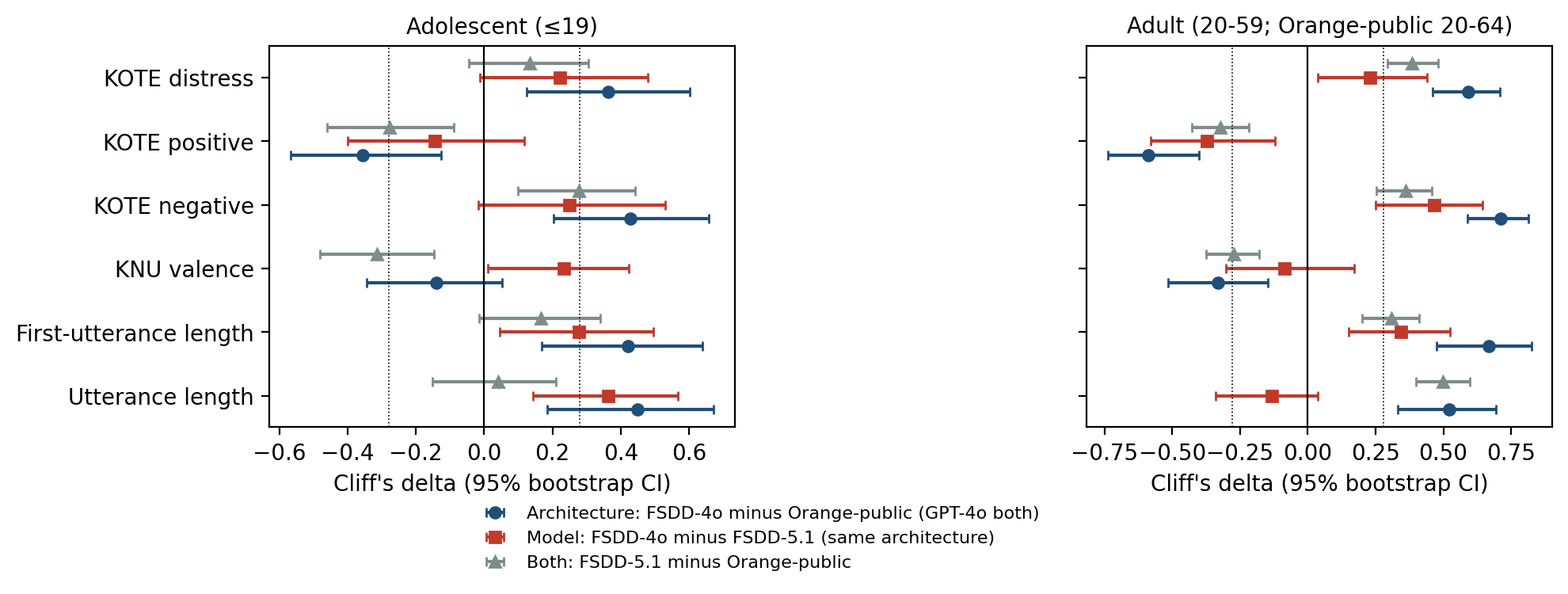}}
\caption{Cliff's δ with 95\% bootstrap CIs for the 3 persona-fixed
contrasts on the common selection, by age stratum. Architecture: FSDD-4o
minus Orange-public (GPT-4o in both); model: FSDD-4o minus FSDD-5.1
(same architecture); both: FSDD-5.1 minus Orange-public. Dotted lines
mark \textbar δ\textbar=0.28 (medium).}
\end{figure}

\subsection{AI Replies Under the 3
Deployments}\label{ai-replies-under-the-3-deployments}

Reply features differed mainly by model (Table 3). Median reply length
was 34 morphemes under Orange-public, 28 under FSDD-4o, and 47 under
FSDD-5.1 (architecture δ=-0.38; model δ=-1.00, almost no overlap of
session medians); the share of replies containing a question was 64\%,
63\%, and 83\% (architecture δ=-0.04; model δ=-0.34); polite endings
were 92\% to 94\% in all 3 arms. Within age strata the architecture
contrast for reply length was δ=-0.16 (95\% CI -0.36 to 0.06) among
adolescents and -0.38 (-0.49 to -0.25) among adults, and the question
share was 83\% against 73\% among adolescents (δ=0.19, -0.06 to 0.44)
and 50\% against 60\% among adults (δ=-0.23, -0.40 to -0.02; Table A9h).
Within FSDD-5.1, the injected band predicted reply length and question
share at fixed turn number, as reported above, which is consistent with
the loop shaping GPT-5.1 replies without proving it; under GPT-4o the
same loop produced replies no longer and no more questioning than the
single prompt.

\textbf{Table 3. AI replies under the 3 deployments of the same 4
personas (common selection; FSDD greeting rows excluded; session-level
medians and shares).} δ architecture = FSDD-4o minus Orange-public; δ
model = FSDD-4o minus FSDD-5.1.

{\def\LTcaptype{none} 
\begin{longtable}[]{@{}
  >{\raggedright\arraybackslash}p{(\linewidth - 10\tabcolsep) * \real{0.1667}}
  >{\raggedright\arraybackslash}p{(\linewidth - 10\tabcolsep) * \real{0.1667}}
  >{\raggedright\arraybackslash}p{(\linewidth - 10\tabcolsep) * \real{0.1667}}
  >{\raggedright\arraybackslash}p{(\linewidth - 10\tabcolsep) * \real{0.1667}}
  >{\raggedright\arraybackslash}p{(\linewidth - 10\tabcolsep) * \real{0.1667}}
  >{\raggedright\arraybackslash}p{(\linewidth - 10\tabcolsep) * \real{0.1667}}@{}}
\toprule\noalign{}
\begin{minipage}[b]{\linewidth}\raggedright
Feature
\end{minipage} & \begin{minipage}[b]{\linewidth}\raggedright
Orange-public (n=475)
\end{minipage} & \begin{minipage}[b]{\linewidth}\raggedright
FSDD-4o (n=63)
\end{minipage} & \begin{minipage}[b]{\linewidth}\raggedright
FSDD-5.1 (n=250)
\end{minipage} & \begin{minipage}[b]{\linewidth}\raggedright
δ architecture (95\% CI)
\end{minipage} & \begin{minipage}[b]{\linewidth}\raggedright
δ model (95\% CI)
\end{minipage} \\
\midrule\noalign{}
\endhead
\bottomrule\noalign{}
\endlastfoot
Reply length, median morphemes & 34 & 28 & 47 & -0.38 (-0.461, -0.289) &
-0.999 (-1, -0.996) \\
Share of replies with a question & 0.636 & 0.625 & 0.833 & -0.039
(-0.19, 0.112) & -0.343 (-0.476, -0.198) \\
Polite endings, \% & 93.334 & 94.445 & 91.667 & 0.085 (-0.07, 0.233) &
0.181 (0.039, 0.336) \\
\end{longtable}
}

\subsection{Within-Session Affect
Change}\label{within-session-affect-change}

The test of within-session change is the arm by half interaction in the
2 unselected arms: Orange-public adults' negative affect rose by 0.013
over the session while FSDD-5.1 set B adults' did not change (difference
-0.017, 95\% CI -0.033 to -0.001); among adolescents the difference was
similar in size and included 0 (-0.016, 95\% CI -0.039 to 0.007), and
positive affect did not differ in either stratum (Table A6).
Session-level changes have standard deviations near 0.10, so these
differences are about one fifth of a standard deviation, and because the
FSDD arms start the session at higher negative affect, regression to the
mean would produce a difference in this direction. Descriptively (Table
4), KOTE negative rose from the first to the second half under
Orange-public (+0.015, \emph{P}\textless.001) and did not change under
FSDD-5.1 (0.000, \emph{P}=.98); on the common selection, FSDD-4o showed
no change among adolescents (+0.009 and -0.001) and a fall in negative
with a rise in positive affect among adults (-0.057 and +0.073, both
\emph{P}≤.001; 29 sessions). Under Green, Red, and Desk, which run other
persona texts, KOTE negative fell and KOTE positive rose over the
session, and the shift survived removal of the final utterance (Table
4a); Orange-school showed no change. Final utterances carried more
gratitude than earlier ones under Orange-public (0.23 vs 0.15) but
barely under FSDD-5.1 (0.08 vs 0.07; Table A6e), consistent with the
interface ending most FSDD sessions before a farewell exchange.

\textbf{Table 4. Within-session change in user affect.} (a) Second-half
minus first-half mean of the KOTE indices by condition, final user
utterance removed, sessions with at least 5 user utterances (Wilcoxon
signed-rank). (b) The 3 deployments of the same 4 personas on the common
selection, by age stratum.

{\def\LTcaptype{none} 
\begin{longtable}[]{@{}
  >{\raggedright\arraybackslash}p{(\linewidth - 10\tabcolsep) * \real{0.2742}}
  >{\raggedleft\arraybackslash}p{(\linewidth - 10\tabcolsep) * \real{0.0323}}
  >{\raggedright\arraybackslash}p{(\linewidth - 10\tabcolsep) * \real{0.4032}}
  >{\raggedright\arraybackslash}p{(\linewidth - 10\tabcolsep) * \real{0.0484}}
  >{\raggedright\arraybackslash}p{(\linewidth - 10\tabcolsep) * \real{0.1935}}
  >{\raggedright\arraybackslash}p{(\linewidth - 10\tabcolsep) * \real{0.0484}}@{}}
\toprule\noalign{}
\begin{minipage}[b]{\linewidth}\raggedright
Condition
\end{minipage} & \begin{minipage}[b]{\linewidth}\raggedleft
n
\end{minipage} & \begin{minipage}[b]{\linewidth}\raggedright
Change in KOTE negative (second minus first half)
\end{minipage} & \begin{minipage}[b]{\linewidth}\raggedright
P
\end{minipage} & \begin{minipage}[b]{\linewidth}\raggedright
Change in KOTE positive
\end{minipage} & \begin{minipage}[b]{\linewidth}\raggedright
P
\end{minipage} \\
\midrule\noalign{}
\endhead
\bottomrule\noalign{}
\endlastfoot
Green (SP, student) & 577 & -0.011 & 0.005 & +0.021 & \textless.001 \\
Red (turn-scripted, 7-turn cap) & 282 & -0.014 & 0.025 & +0.022 &
0.005 \\
Orange-school (SP, persona set A) & 157 & +0.003 & 0.999 & -0.003 &
0.943 \\
Orange-public (SP, persona set B) & 475 & +0.015 & \textless.001 &
+0.004 & 0.556 \\
FSDD-5.1 (SA, progress loop; all personas) & 444 & -0.000 & 0.983 &
+0.009 & 0.361 \\
Desk (AP, no progress) & 485 & -0.009 & 0.008 & +0.027 &
\textless.001 \\
\end{longtable}
}

{\def\LTcaptype{none} 
\begin{longtable}[]{@{}
  >{\raggedright\arraybackslash}p{(\linewidth - 12\tabcolsep) * \real{0.1429}}
  >{\raggedright\arraybackslash}p{(\linewidth - 12\tabcolsep) * \real{0.1429}}
  >{\raggedright\arraybackslash}p{(\linewidth - 12\tabcolsep) * \real{0.1429}}
  >{\raggedright\arraybackslash}p{(\linewidth - 12\tabcolsep) * \real{0.1429}}
  >{\raggedright\arraybackslash}p{(\linewidth - 12\tabcolsep) * \real{0.1429}}
  >{\raggedright\arraybackslash}p{(\linewidth - 12\tabcolsep) * \real{0.1429}}
  >{\raggedright\arraybackslash}p{(\linewidth - 12\tabcolsep) * \real{0.1429}}@{}}
\toprule\noalign{}
\begin{minipage}[b]{\linewidth}\raggedright
Age
\end{minipage} & \begin{minipage}[b]{\linewidth}\raggedright
Arm
\end{minipage} & \begin{minipage}[b]{\linewidth}\raggedright
n
\end{minipage} & \begin{minipage}[b]{\linewidth}\raggedright
Change in KOTE negative
\end{minipage} & \begin{minipage}[b]{\linewidth}\raggedright
P
\end{minipage} & \begin{minipage}[b]{\linewidth}\raggedright
Change in KOTE positive
\end{minipage} & \begin{minipage}[b]{\linewidth}\raggedright
P
\end{minipage} \\
\midrule\noalign{}
\endhead
\bottomrule\noalign{}
\endlastfoot
all ages & Orange-public (single prompt, GPT-4o) & 475 & +0.015 &
\textless.001 & +0.004 & 0.556 \\
all ages & FSDD-4o set B (stage-adaptive, GPT-4o) & 63 & -0.024 & 0.022
& +0.036 & \textless.001 \\
all ages & FSDD-5.1 set B (stage-adaptive, GPT-5.1) & 250 & -0.002 &
0.736 & +0.005 & 0.615 \\
Adolescent (≤19) & Orange-public (single prompt, GPT-4o) & 84 & +0.022 &
0.027 & -0.012 & 0.381 \\
Adolescent (≤19) & FSDD-4o set B (stage-adaptive, GPT-4o) & 29 & +0.009
& 0.815 & -0.001 & 0.609 \\
Adolescent (≤19) & FSDD-5.1 set B (stage-adaptive, GPT-5.1) & 82 &
+0.005 & 0.554 & -0.010 & 0.188 \\
Adult (20-59; Orange-public 20-64) & Orange-public (single prompt,
GPT-4o) & 267 & +0.015 & 0.011 & +0.010 & 0.279 \\
Adult (20-59; Orange-public 20-64) & FSDD-4o set B (stage-adaptive,
GPT-4o) & 29 & -0.057 & 0.001 & +0.073 & \textless.001 \\
Adult (20-59; Orange-public 20-64) & FSDD-5.1 set B (stage-adaptive,
GPT-5.1) & 145 & -0.004 & 0.534 & +0.011 & 0.235 \\
\end{longtable}
}

\subsection{Supporting Contrasts}\label{supporting-contrasts}

The other comparators are reported in full in Multimedia Appendix 2
(Tables A4-A7). In brief, FSDD-5.1 adolescents did not persist longer
than Green adolescents (δ=0.02) but did than Orange-school adolescents
(δ=0.27), a comparison in which persona text, solution-giving rules,
architecture, model, and site all differ; FSDD-5.1 adults wrote longer
utterances than Red adults (δ=0.20) without a distress difference
(δ=-0.04), and longer utterances with higher distress than Desk adults
(δ=0.36 and 0.30), the same-model deployment without the loop, whose
older-adult majority persisted far longer than FSDD-5.1's older adults
(δ=-0.30) inside a guided course. System risk flags are defined
differently in the two generations (a per-utterance GPT-4o-mini
classifier over 9 categories in the first, high or critical ratings from
an 11-category classifier in the second) and are described, not
compared, in Table A7; they marked 0.8\% to 3.4\% of user utterances by
condition. After a flagged utterance the AI reply was longer than after
unflagged ones (median 50 vs 47 morphemes under FSDD-5.1, 40 vs 32 under
Orange-public) and less often a question (75\% vs 84\%, 64\% vs 67\%;
Table A7c); in the first generation the site's telephone number was
appended to the reply, and in the second a referral was returned to the
interface (Multimedia Appendix 1). What happened to the user afterward
is not logged.

\section{Discussion}\label{discussion}

\subsection{Principal Results}\label{principal-results}

With the persona prompt held constant, the stage-adaptive architecture
was associated with the affect of user utterances under both
conversation models, and with their length under GPT-4o. Under GPT-4o,
the model shared with the single-prompt deployment, stage-adaptive users
wrote utterances that a Korean emotion classifier rated more negative,
more distressed, and less positive, with medium to large effects among
adolescents and adults, and the affect differences were attenuated but
remained after adjustment for utterance length; under GPT-5.1 the affect
differences from the single prompt appeared with medium effects, but
adolescents showed no length difference. Users did not stay longer under
the stage-adaptive design, whose exits are capped by the interface. In
the 2 larger arms, adults' negative affect rose over the session under
the single prompt relative to the stage-adaptive arm, a small difference
that regression to the mean could produce. On the AI side, reply length
and question rate differed mainly by model; with the model held at
GPT-4o, stage-adaptive replies were nonetheless shorter than
single-prompt replies (δ=-0.38). The progress score itself rose at the
instructed rate, mostly in steps of exactly 10, and conversations ended
through the server's threshold, the user's button, or dropout, with the
model's closing language rare even in the closure band.

\subsection{Interpretation and Comparison With Prior
Work}\label{interpretation-and-comparison-with-prior-work}

The 3 persona-fixed deployments form an incomplete factorial: single
prompt on GPT-4o, stage-adaptive on GPT-4o, stage-adaptive on GPT-5.1.
Neither contrast isolates a single factor. The architecture contrast
holds the model and the persona constant and still differs in prompt
assembly, the response-rule block, the greeting, speech handling, sites,
and a gap of about 13 months between the median session dates; the model
contrast holds the architecture and persona constant and differs in
period, site mix, and possibly the GPT-4o snapshot. Both share the
FSDD-4o arm, so any peculiarity of that arm would move both contrasts;
the bootstrap difference between them (KOTE negative 0.25, 95\% CI
0.13-0.38 among adults; 0.18, 0.03-0.34 among adolescents) is the only
formal test; it rests on 29 sessions per stratum, and the FSDD-4o adults
come from 2 sites, so site-level variation cannot be estimated for them.
Within FSDD-5.1, replacing the set B personas with informal characters
changed the AI's register (polite endings 89\% vs 22\% of replies in the
full sample, Table A3) but not what users wrote, so the persona does not
account for the differences. Reply length and question share changed
mainly with the model; under GPT-4o, where the user-side differences
were also present, stage-adaptive replies were shorter and no more
questioning than single-prompt replies (architecture δ=-0.38 and -0.04),
so the longer, more questioning GPT-5.1 replies cannot be the mechanism
behind the user-side differences.

Two features of the data limit what can be attributed to the stage loop.
First, the largest contrasts are in the first utterance (adults δ=0.67
for its length under GPT-4o), and the negative-affect gap is largest at
the first utterance and narrows thereafter; at that point no progress
score has yet been re-injected. Whatever produces the first-utterance
difference is present from the start of the session: the greeting
(Orange logs none), the assembled prompt and its response-rule block,
the populations and sites, or the speech logging. Removing the first
utterance leaves the later differences in place (adults δ=0.64 for KOTE
negative), so the pattern is not confined to it, but the loop cannot be
the whole explanation. Second, the speech handling differed, with FSDD
concatenating segments that Orange overwrote, and input mode is not
logged, so a keyboard-only analysis is impossible. The affect contrasts,
unlike the length contrasts, survive adjustment for length, and Desk,
which concatenates like FSDD and runs the same model and assembly
without the loop, had adult utterances shorter than Orange-public's
(median 5 vs 6 morphemes against 8.5 under FSDD-5.1; Table A5), which
argues against the logging difference as the source of the length gap
but does not exclude it. The score itself behaves as a counter, so
``stage'' here means a server-held, turn-indexed state rather than an
assessed stage of the conversation, and the association between the
injected band and the AI's behavior is confounded by the user content
that drives both. What remains on the architecture side is the assembled
prompt with the stage loop and the response-rule block; the Desk
contrast points to the loop (FSDD-5.1 adults wrote longer utterances
with higher distress than Desk adults, δ about 0.3) but is confounded
with Desk's course context and older-adult population.

The within-session affect result is small and should be read as such.
The 3 conditions without a positive drift in the full set (FSDD-5.1,
Orange-school, Orange-public) are the 3 that run the second-generation
persona texts or the Orange character set, whereas Green, Red, and Desk
showed the shift toward positive affect; users chose a character in all
conditions, so character selection does not separate the two groups, and
no single design feature in Table 1 does. Neither Orange-public nor
FSDD-5.1 produced the turn toward positive affect that human counselors
use to
close\textsuperscript{\citeproc{ref-althoff2016large}{17},\citeproc{ref-zhang2020balancing}{18}};
FSDD-4o did among adults, on 29 sessions, and not among adolescents.

Two readings of more negative emotional language are open, and the logs
cannot choose between them. On the first, it is a feature of a working
conversation: client emotional expression during therapy is associated
with better outcomes with a medium-to-large effect across 43
studies\textsuperscript{\citeproc{ref-peluso2018emotional}{48}},
productive sessions pass through global distress to more differentiated
emotions\textsuperscript{\citeproc{ref-pascualleone2007emotional}{49}},
change is often preceded by a transient rise in
disturbance\textsuperscript{\citeproc{ref-hayes2007change}{50}}, putting
a feeling into words is itself a regulatory
act\textsuperscript{\citeproc{ref-lieberman2007putting}{51},\citeproc{ref-torre2018putting}{52}},
and in expressive writing moderate use of negative-emotion words
predicted later health while disclosure produces transient mood
worsening before
benefit\textsuperscript{\citeproc{ref-pennebaker1997writing}{53}--\citeproc{ref-stiles1987fever}{56}}.
More negative disclosure to a machine is also consistent with lower
impression management toward
computers\textsuperscript{\citeproc{ref-lucas2014only}{57}} and with
disclosure benefits from
chatbots\textsuperscript{\citeproc{ref-ho2018psychological}{58}--\citeproc{ref-park2023effect}{60}}.
On the second reading, the same language marks distress elicited in an
unattended kiosk, in about 3 in 10 sessions from a minor, in a session
that 47\% of users who spoke leave without closure, that the server ends
at a threshold, and in which the model's closing language is rare; every
study behind the first reading measured expression in human therapy or
in writing, with outcomes and follow-up that these logs lack, and the
kiosk's response to flagged content is a telephone number or a referral
whose uptake is unknown. The design under study was associated with more
negative language. Negative affect was higher under FSDD-5.1 than under
Orange-public from the start of the session; over the session it did not
change under FSDD-5.1, whereas it rose slightly under Orange-public
(Table 4), a small difference that regression to the mean could produce.
Whether the design contains what users express cannot be shown without
outcome data. Chiu et al observed that LLM therapists tend to give
advice when clients share
emotions\textsuperscript{\citeproc{ref-chiu2024computational}{25}};
whether a stage rule curbs that tendency could not be tested here,
because we had no validated marker of advice.

Whether longer and more negative utterances amount to deeper
self-disclosure is a question about the construct rather than about
measurement error. Self-disclosure research grades depth by content:
factual information is the shallowest layer, thoughts the intermediate,
and feelings the
deepest\textsuperscript{\citeproc{ref-lee2020hear}{59},\citeproc{ref-altman1973social}{61},\citeproc{ref-barak2007degree}{62}},
and disclosure of distress is treated as the intimate end of that
scale\textsuperscript{\citeproc{ref-kahn2001distress}{63},\citeproc{ref-omarzu2000disclosure}{64}},
one that builds rather than damages new
relationships\textsuperscript{\citeproc{ref-graham2008positives}{65}}.
On that reading, higher classifier-rated distress and sadness in longer
utterances is the pattern expected of deeper disclosure. Two further
results are consistent with this reading. The labels that rose most
under the stage-adaptive design were burden, disappointment,
self-defeat, and despair rather than irritation or anger, which argues
against annoyance with the machine as the source, although the distress
index, a maximum over 4 labels, rises with utterance length (Spearman
ρ=0.31 at the utterance level) and is therefore reported length-adjusted
as well. The differences also held with the first utterance removed and
within utterances 2 to 5, so they are not an artifact of the greeting
that precedes the FSDD arms' first utterance; the negative-affect gap
was largest at the first utterance and narrowed thereafter, while the
length gap persisted. The exit data do not support a reading in which
the stage-adaptive design lowers early resistance: the probability of
ending at the first 2 utterances was 0.26 and 0.23 for FSDD-5.1 set B
adults against 0.20 and 0.29 for Orange-public adults. These remain
inferences from automatic affect scores. A blind rating of sampled
transcripts against a depth scheme such as information, thoughts, and
feelings\textsuperscript{\citeproc{ref-barak2007degree}{62}} is the
direct test, and until it is done we describe the findings as length and
affect, not depth.

\subsection{Limitations}\label{limitations}

The study is observational. The deployments differ in prompt assembly,
response rules, greeting, speech handling, sites, and period as well as
in architecture and model, so all differences are associations, and the
factorial is incomplete.

\subsection{Conclusions}\label{conclusions}

In 8416 real-world kiosk sessions, with the persona held constant across
3 deployments and 2 conversation models, a counseling stage that the
server holds and re-injects was associated with more negative and more
distressed user utterances under both models, and with longer utterances
under GPT-4o, but not with longer conversations; reply length and
question rate differed mainly by model. The association remained,
attenuated, after adjustment for utterance length, but it rests on a
small, provider-selected GPT-4o arm, it is already present in the first
utterance before any stage is re-injected, and the logs contain no
outcome. Because the state is logged, the design can be audited. An
experiment that randomizes re-injection of the progress score on one
model, with the persona and response rules fixed, input mode logged, and
a post-session mood item and a follow-up after any risk flag collected,
would test whether the loop itself produces these differences and
whether they help or harm.

\section{Acknowledgments}\label{acknowledgments}

The service logs, the session-to-character mapping files, and the
technical documentation were provided by NEXV, whose re-verification of
the architecture descriptions against the code and the production prompt
database corrected the comparison design used here. Author contributions
(CRediT): NEXV AI Team (HyunJi Yoon, Hwangoo Song, Se-ill Yun, Woorim
Cho), software (design and operation of the service), resources, data
curation, validation (independent reproduction of the main tables from
the delivered data), and writing (review and editing); JCK,
conceptualization, methodology, formal analysis, visualization, and
writing (original draft). All authors approved the final version.
Funding: this work received no specific funding. Conflicts of interest:
the NEXV AI Team authors are employees of NEXV, which operates the
service studied; JCK declares no competing interests.

\section{Data Availability}\label{data-availability}

The logs contain sensitive personal information and were provided under
a non-disclosure agreement; they cannot be shared. All aggregate tables
are provided in Multimedia Appendix 2; the analysis code is available
from the corresponding author.

\section{Abbreviations}\label{abbreviations}

AI: artificial intelligence; CI: confidence interval; FSDD: Four-Stage
Deep Dialogue; HR: hazard ratio; IQR: interquartile range; IRR:
incidence rate ratio; KOTE: Korean Online That-gul Emotions; LLM: large
language model

\section{Multimedia Appendices}\label{multimedia-appendices}

\begin{itemize}
\tightlist
\item
  Multimedia Appendix 1: Technical description of the deployments,
  provider rules and corrections applied, and definitions of the text
  measures and AI reply markers.
\item
  Multimedia Appendix 2: Supporting analyses, Tables A1-A10 and Figures
  A1-A4 (sample and flow, mechanism, register check, persistence,
  full-sample utterance contrasts, within-session change, risk flags,
  first-utterance checks, the FSDD-4o arm, review checks).
\end{itemize}

\section*{References}\label{references}
\addcontentsline{toc}{section}{References}

\protect\phantomsection\label{refs}

\end{document}